\documentclass[conference]{IEEEtran}
\usepackage{times}

\usepackage[numbers]{natbib}
\usepackage{multicol}
\usepackage{amsmath,amssymb}
\usepackage[bookmarks=true]{hyperref}
\usepackage{acro}
\usepackage{booktabs}
\usepackage{multirow}
\usepackage[font=small,hypcap=false]{caption}
\usepackage{graphicx}
\usepackage{cuted}
\usepackage[table]{xcolor}
\definecolor{fbred}{HTML}{E5383F}
\definecolor{fbgreen}{HTML}{16B86A}
\definecolor{fbblue}{HTML}{1E8FDD}
\definecolor{tagspatial}{HTML}{1F77B4}
\definecolor{tagsemantic}{HTML}{2E8B57}
\definecolor{tagmotion}{HTML}{D9731A}
\definecolor{taglong}{HTML}{7B5AA6}
\definecolor{tablerow}{HTML}{E5F7EF}
\newcommand{\altrow}{\rowcolor{tablerow}}

\DeclareAcronym{llm}{short = LLM, long = large language model}
\DeclareAcronym{vlm}{short = VLM, long = vision-language model}
\DeclareAcronym{sft}{short = SFT, long = supervised fine-tuning}
\DeclareAcronym{rl} {short = RL,  long = reinforcement learning}
\DeclareAcronym{vla}{short = VLA, long = vision-language-action model}
\DeclareAcronym{method}{short = AuroRUA, long = AuroRUA, first-style = short}
\DeclareAcronym{reft}{short = ReF\textsuperscript{2}T, long = reflective fine-tuning, pdfstring = ReF2T}

\begin{document}

\title{AuroRUA: Training VLMs into Open-Source Robot-Use Agents with Reflective Fine-Tuning}




%

\author{\authorblockN{Rui Li\textsuperscript{1} \qquad
Zexin He\textsuperscript{1} \qquad
Chengkai Jin\textsuperscript{1} \qquad
Zhi Hou\textsuperscript{2} \qquad
Xingang Pan\textsuperscript{1}}
\authorblockA{\textsuperscript{1}S-Lab, Nanyang Technological University \qquad \textsuperscript{2}ACE Robotics\\[3pt]
\href{https://auro-rua.github.io/}{\textcolor[HTML]{3A7EBF}{\texttt{https://auro-rua.github.io/}}}}}

\maketitle

\begin{strip}
\centering
\includegraphics[width=\textwidth]{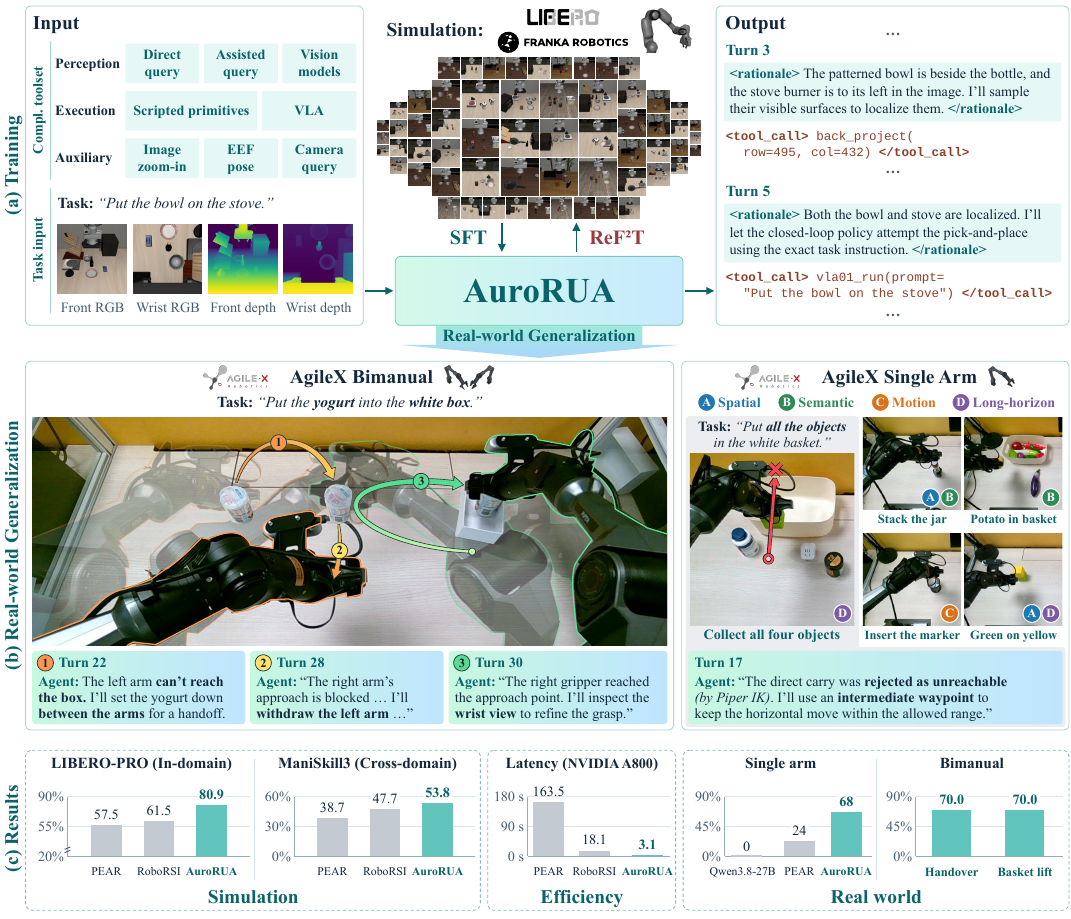}
\captionof{figure}{\textbf{Overview of \acs{method}.}
\textbf{(a) Training.} Given a task, observations, and a designed complementary toolset, the agent outputs tool calls with a short rationale explaining its intent.
\textbf{(b) Real-world generalization.} Although trained only on synthetic LIBERO assets with a single Franka arm, the agent generalizes to novel real-world tasks on unseen bimanual and single-arm AgileX Piper embodiments. In the bimanual task, the left arm cannot reach the box, so the agent hands the yogurt over to the right arm and withdraws the left arm to make way. In the single-arm task, it adds an intermediate waypoint after the inverse kinematics (IK) solver of Piper rejects the direct motion.
\textbf{(c) Results.} \acs{method} outperforms prior trained methods on LIBERO-PRO (in-domain) and ManiSkill3 (cross-domain) with notably lower latency. It also outperforms the compared methods on real-world single-arm tasks.}
\label{fig:teaser}
\end{strip}
\clearpage
\acreset{method}

\begin{abstract}

While proprietary \acp{vlm} have demonstrated remarkable performance in robot manipulation, the recipe for training a corresponding open-source robot-use agent remains an open question. To this end, we present \ac{method}, a robot-use agent trained with a proper harness and an effective self-training scheme. We design a harness comprising a complementary toolset, offering alternative perception and execution solutions in challenging tasks while remaining simple to learn. 
We further propose \ac{reft}, a reflection-guided self-training method that improves the agent by learning from its own mistake-recovery trajectories. Unlike unguided self-exploration from the beginning of a task, \ac{reft} guides the agent on both \textit{where to explore}, by resuming exploration from the turn at the root of the failure, and \textit{how to explore}, by leveraging reflections from an audit agent to discover more promising solutions. This enables more effective and targeted learning from failures.
Trained with LIBERO assets in pure simulation with a single Franka arm, \ac{method} generalizes effectively to real-world unseen objects and tasks, using previously unseen AgileX Piper single-arm and bimanual setups. Quantitatively, \ac{method} achieves an 80.9\% success rate on all four suites of LIBERO-PRO, with better generalization on ManiSkill3 than prior methods. Additionally, \ac{method} executes 5--50$\times$ faster than prior methods with extensive reasoning.

\end{abstract}
\acresetall

\IEEEpeerreviewmaketitle

\section{Introduction}
Recent proprietary models demonstrate remarkable performance in robot manipulation~\cite{anthropic2026claude,cai2026has}, where \ac{llm} agents natively solve challenging tasks across synthetic and real-world scenes~\cite{zhang2026harness,zhang2026playful,fu2026cap}, flexibly using tools and functions. While this arouses a surge of interest in developing agentic robot policies, many endeavors are focused on harness design~\cite{zhang2026harness,wen2026roborsi,li2026robo,ding2026zetta}, and the recipe for training an open-source robot-use agent remains an open question.

\par
Previous and a few concurrent works explore this direction in three ways: imitation learning by \ac{sft} from proprietary teacher demonstrations~\cite{liu2026guava}, \ac{rl}~\cite{tang2026training,li2026neso}, and the combination of both~\cite{hu2026roma,guo2026fast,liu2026agenticroborl}. Yet the recipes have not converged due to the complexity of a systematic design, containing both harness and model training: In the agent harness for \ac{sft}, using fixed, task-related, high-level tool primitives~\cite{liu2026guava} leads to better semantic interpretations for learning but limits action flexibility, which may hurt performance on complex tasks. While low-level code output~\cite{fu2026cap} enables more flexible executions, the high variety in code hinders learning from proprietary teachers, particularly when extensive demonstrations are costly to acquire. For model training, recent approaches~\cite{hu2026roma,liu2026agenticroborl,tang2026training} adopt standard \ac{rl} strategies such as group relative policy optimization (GRPO)~\cite{shao2024deepseekmath} for post-training. As these approaches rely on agents' free exploration to collect episodes, the informative behaviors useful for improving themselves are generally sparse and hard to acquire, particularly for challenging tasks~\cite{tang2026training} that the original agents mostly fail on. As a result, learning is relatively expensive and time-consuming.

\par
In this paper, we show that an open-source robot-use agent can be trained from a \ac{vlm} with an effective self-training scheme paired with a proper harness. We design a harness with a complementary toolset whose tools implement related or partially overlapping functionalities from different perspectives. They can be flexibly combined and offer alternative perception and execution solutions under tool failures, while the tool-calling protocol remains simple to learn.
Based on the fine-tuned model from teacher demonstrations, we propose \ac{reft}, a reflection-guided self-training method that improves the agent from its own mistake-recovery trajectories. 
Unlike prior methods~\cite{aksitov2023rest,yuan2023scaling,shao2024deepseekmath} that rely on the agent's unguided self-exploration from the beginning of a task, \ac{reft} provides targeted guidance on two aspects of exploration: (1) \textit{where to explore}: \ac{reft} resumes exploration from the failure turn of a previously failed rollout, i.e., the turn at the root of the failure; and (2) \textit{how to explore}: an audit agent generates a task reflection to guide the exploration and help the agent avoid its previous mistakes.
By concentrating exploration on critical turns that cause failures and guiding the agent toward alternative, more promising solutions, \ac{reft} enables more effective and targeted learning from mistakes in robot manipulation.

\par
Trained only in simulation with LIBERO assets using a single Franka arm, \ac{method} generalizes effectively to \textit{real-world} unseen objects and tasks, with either a previously unseen AgileX Piper \textit{single} arm or \textit{bimanual} arms: As shown in Figure~\ref{fig:teaser} (b), although not trained for the embodiment or exposed to these error types before, \ac{method} correctly reacts to inverse kinematics (IK) errors and finds alternative motions, and plans object handovers critical for bimanual task accomplishment. 
Quantitatively, \ac{method} achieves an 80.9\% success rate on the full four suites of LIBERO-PRO~\cite{zhou2025libero} for in-domain evaluation and 53.8\% on ManiSkill3~\cite{tao2024maniskill3} for cross-domain evaluation, outperforming prior trained methods. Meanwhile, it achieves 5--50$\times$ faster inference than recent methods~\cite{cai2026has,tang2026training} due to succinct reasoning and tool calls.

\par
To summarize, our contributions are as follows. (i) We propose a robot-use agent training pipeline that leverages effective self-training with a proper harness for generalizable robot manipulation. (ii) We propose \ac{reft}, a reflection-guided self-training scheme that effectively corrects the agent's own erroneous behaviors by guided exploration from the failure turn. (iii) We show that \ac{method} yields consistent improvements over prior methods under in-domain, cross-domain, and real-world settings with faster inference, and is capable of handling errors that are unseen in training.

\section{Related Work}
\label{sec:related}
This section reviews prior work from three aspects: harnesses for robot-use agents, the training of robot-use agents, and learning from self-generated rollouts.

\noindent\textbf{Harnesses for robot-use agents}. A harness defines the tools through which an \ac{llm} agent perceives the scene and controls the robot. Harness VLA~\cite{zhang2026harness} exposes a frozen \ac{vla} as a retryable contact-rich primitive and composes it with a small library of analytic primitives, guided by memory built from execution traces. VoLo~\cite{chen2026volo} treats the \ac{vla} as an interruptible tool that the agent steers mid-rollout, alongside vision models and action primitives. Other works let the proprietary model act directly as the policy and study the interface design~\cite{wu2026embo,he2026acap}, or evolve the harness from experience by accumulating skills, runtime critics, and recovery strategies while keeping the model frozen~\cite{zhang2026playful,ding2026zetta}. These works design harnesses to make proprietary models perform better, rather than to facilitate the training of open-source models. In contrast, our harness is designed for model training with tools that foster both an enriched action space and a practical interface for open-source models to learn from.

\noindent\textbf{Training robot-use agents}. One line of work relies on \ac{sft}. Guava~\cite{liu2026guava} and SenseNova-RoboRSI~\cite{cai2026has} fine-tune open-source agents on trajectories collected in their harnesses, while Robo-COP~\cite{zhang2026co} fine-tunes the \ac{vla} policy called by the agent on demonstrations curated from deployment. Such methods are bounded by the collected data, and the agent cannot improve further through its own capability. Post-training methods mostly adopt on-policy \ac{rl}. Recent methods~\cite{liu2026agenticroborl,hu2026roma,guo2026fast} apply \ac{rl} after \ac{sft} to further improve performance, while some~\cite{tang2026training,li2026neso} train the agent using \ac{rl} alone, without demonstrations. However, \ac{rl} requires the model to roll out on tasks where even its own success rate is low, which is compute-heavy and makes learning difficult. Different from these methods, \ac{reft} does not directly apply \ac{rl} algorithms such as GRPO~\cite{shao2024deepseekmath}. Instead, it fine-tunes the model on its own rollouts guided by reflections from an audit agent, which teaches the model to recover from mistakes and learn effectively.

\noindent\textbf{Learning from self-generated rollouts}. \Acp{llm} can be further improved with their own outputs. Online \ac{rl} methods such as GRPO~\cite{shao2024deepseekmath} sample a group of rollouts for each task and update the policy with their relative rewards. Rejection sampling fine-tuning (RFT)~\cite{yuan2023scaling} samples multiple solutions for each problem and fine-tunes the model on the correct ones. ReST~\cite{gulcehre2023reinforced} and ReST$^{EM}$~\cite{singh2023beyond} iterate between sampling outputs from the current model, filtering them by reward, and fine-tuning on the filtered set, which also extends to multi-step agents~\cite{aksitov2023rest}. STaR~\cite{zelikman2022star} further regenerates rationales for failed questions given the correct answer as a hint. These methods mostly sample entire rollouts from scratch without guidance, yielding few training samples for challenging tasks. Some works instead learn from corrected failures, by splicing a failed trajectory at its first error with an existing successful or expert one~\cite{yuan2025agent,wang2025steca}, rewriting failed outputs with a separate reflection model~\cite{dou2024reflection}, or resampling before a detected failure~\cite{zhang2026videcide}. These methods are designed for language agents or video reasoning instead of robot manipulation, and their corrections are not explored by the agent itself under guidance. In contrast, \ac{reft} restores the simulator to the failure turn of a failed rollout, where the agent explores the correction on its own under the guidance of a failure-specific reflection.

\section{Method}
\label{sec:method}

\begin{figure*}[t]
\centering
\includegraphics[width=\textwidth]{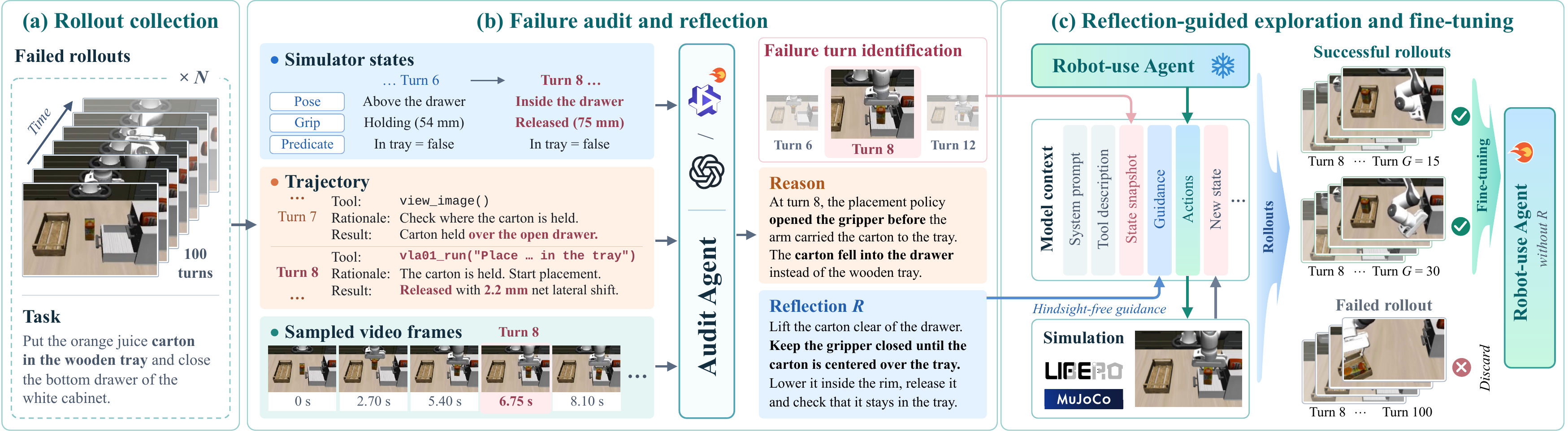}
\caption{\textbf{Reflective fine-tuning (\acs{reft}).}
(a) We collect failed rollouts from the policy agent.
(b) The audit agent identifies the root failure turn (Turn~8 in the above) by comparing simulator states, tool calls, and sampled video frames. Red highlights mark the cues that inform its decision.
(c) We restore the simulator snapshot and resume the rollout from the failure turn, guided by the audit agent's reflection~$R$. We keep only the successful replays for fine-tuning and omit $R$ from the input.}
\label{fig:reft}
\end{figure*}

\subsection{Problem Setup}
\label{sec:setup}
Given a language instruction $O$ and observations $S$, including camera images, depth maps, \textit{etc.}, a robot-use agent outputs rationales $Z$ and actions $A$ to complete a manipulation task:
\begin{equation}
(Z, A) \sim P_\theta(\,\cdot \mid S, O, H),
\label{eq:io}
\end{equation}
where $P_\theta$ is the agent policy with weights $\theta$ and $H$ is the harness. The harness is the set of tools that the agent calls to perceive the scene and operate the robot. In this paper, $H$ contains only embodied tools. Each action is a call to a tool in $H$, and each rationale explains the motivation for the action in about two to three sentences. Both action and rationale are lightweight, keeping inference efficient.

The agent works in multiple turns. At turn $i$, it observes $s_i$ and produces a rationale $z_i$ followed by an action $a_i$. An episode of $T$ turns gives $S=(s_1,\dots,s_T)$, $Z=(z_1,\dots,z_T)$, and $A=(a_1,\dots,a_T)$, and the policy factorizes over turns:
\begin{equation}
P_\theta(Z, A \mid S, O, H) = \prod_{i=1}^{T} P_\theta(z_i, a_i \mid s_{\le i}, z_{<i}, a_{<i}, O, H).
\label{eq:policy}
\end{equation}
Let $Y \in \{0,1\}$ indicate whether an episode succeeds. We aim to train an open-source policy $P_\theta$ that achieves a high success rate on complex tasks:
\begin{equation}
\max_{\theta} \; \mathbb{E}_{O \sim \mathcal{D}} \, \mathbb{E}_{(Z, A) \sim P_\theta} \left[ Y \right],
\label{eq:objective}
\end{equation}
where $\mathcal{D}$ denotes the task distribution.

\subsection{Demonstration Collection with a Complementary Toolset}
\label{sec:diversity}
Learning from teacher demonstrations gives the student the ability to replicate its embodied task-solving capability. However, fixed, task-related, high-level tool primitives~\cite{liu2026guava} limit action flexibility and may hurt performance on complex tasks, while low-level code output~\cite{fu2026cap} produces highly varied code that is challenging for the student to mimic when data collection is expensive. We therefore design a complementary toolset whose tools implement related or partially overlapping functionalities from different perspectives. They can be flexibly combined and offer alternative perception and execution solutions under tool failures, while the tool-calling protocol remains simple to learn.

\noindent\textbf{Toolset composition}. Just as an \ac{llm} can solve a coding problem in multiple ways, a robot-use agent can accomplish the same task with different implementations. The complementary toolset thus provides multiple implementations of the same capability, each suited to different scenarios. They serve as alternatives to one another and help the agent solve complex tasks. Specifically, the toolset enriches the tools for perception and execution, and supplements them with auxiliary tools.

\noindent (1) \textit{Perception complementary toolset}. We design a toolset that provides three levels of tools with different features. (i) Direct query: the agent outputs pixel coordinates to query 3D positions and grasp positions, which is native to a \ac{vlm} agent. (ii) Assisted query: on top of direct query, probing tools such as 2D grids and plane fitting assist the agent's region-level perception, particularly for locating precise placement positions. (iii) Pretrained vision models: a toolchain of SAM~3~\cite{carion2026sam} and Contact-GraspNet~\cite{sundermeyer2021contact} provides object masks and grasp poses as alternative vision-specialized tools.

\noindent (2) \textit{Execution complementary toolset}. The toolset supports both scripted and \ac{vla}-based manipulation, with $\pi_{0.5}$~\cite{intelligence2025pi_} as the \ac{vla}. Unlike prior work that restricts the \ac{vla} to grasping or other constrained phases~\cite{zhang2026harness}, our agent can flexibly call the \ac{vla} to grasp, to place, or to complete an entire task. For scripted manipulation, we provide tools that change the position, the orientation, or both jointly, so that multiple degrees of freedom can be changed simultaneously, and different solutions can therefore be combined.

\noindent (3) \textit{Auxiliary tools}. The toolset further provides tools that assist both perception and execution, such as image zoom-in, end-effector pose description, and camera parameter query, to let the agent better understand the task layout and the proprioceptive states.

\noindent\textbf{Random tool dropout}. The teacher may favor certain tools and overlook others that suit the task better. During data collection, we therefore randomly drop out a subset of tools in part of the episodes, which encourages the teacher to use the remaining ones. The dropout levels progressively extend from perception tools to execution and auxiliary tools.

\subsection{Reflective Fine-Tuning (\texorpdfstring{ReF\textsuperscript{2}T}{ReF2T})}
\label{sec:reft}
Further improving the trained agent from its own rollouts is crucial. Prior methods~\cite{tang2026training,liu2026agenticroborl} apply standard \ac{rl}, where the agent explores each task freely from the start. In this setting, rollouts that help the agent improve tend to be scarce, especially on hard tasks where it rarely succeeds, which makes training relatively costly. We thus propose \ac{reft} (Figure~\ref{fig:reft}), which trains the agent on its own recovered failures under the guidance of reflections. Rather than restarting a failed task from scratch, \ac{reft} resumes it at the turn that fundamentally caused the failure, and a reflection from an audit agent guides the agent to avoid the prior mistake.

\noindent\textbf{Reflection-guided exploration}. Given the agent trained by \ac{sft}, we roll it out on the training set and focus on the failed episodes (Figure~\ref{fig:reft}~(a)). For a failed episode with observations $S$, rationales $Z$, and actions $A$, we identify the failure turn $k$ that fundamentally caused the failure and obtain a reflection $R$ from hindsight information. Instead of the unguided inference in Eq.~\eqref{eq:policy}, the agent then resumes the episode from turn $k$ conditioned on $R$ (Figure~\ref{fig:reft}~(c)):
\begin{equation}
\tilde{z}_i, \tilde{a}_i \sim P_\theta(\,\cdot \mid \tilde{s}_{\le i}, \tilde{z}_{<i}, \tilde{a}_{<i}, O, H, R), \quad i \ge k,
\label{eq:reft}
\end{equation}
where the tilde marks the resumed rollout. The resumed rollout thus concentrates the exploration on the turn at the root of the failure, while $R$ guides the agent to avoid the mistake made at that turn. The turns before $k$ are kept from the failed episode, and the scene at turn $k$ is restored from the simulator state saved in LIBERO~\cite{liu2023libero}. We keep the resumed rollouts that succeed and use them as additional training data with the same supervised objective as in \ac{sft}. Note that $R$ is excluded from the input during training, i.e., the agent is trained in the form of Eq.~\eqref{eq:policy}, so that the corrective behaviors are internalized into the model weights.

\begin{table*}[t]
\centering
\setlength{\tabcolsep}{7.37pt}
\begin{tabular}{lccccccccccccc}
\toprule
 & & & \multicolumn{2}{c}{Spatial} & \multicolumn{2}{c}{Object} & \multicolumn{2}{c}{Goal} & \multicolumn{2}{c}{Long} & \multicolumn{2}{c}{Average} & \\
\cmidrule(lr){4-5} \cmidrule(lr){6-7} \cmidrule(lr){8-9} \cmidrule(lr){10-11} \cmidrule(lr){12-13}
\multirow{-2}{*}{Method} & \multirow{-2}{*}{Model size} & \multirow{-2}{*}{Exp.} & Task & Pos. & Task & Pos. & Task & Pos. & Task & Pos. & Task & Pos. & \multirow{-2}{*}{Overall} \\
\midrule
\multicolumn{14}{l}{\textit{Harness with proprietary models}} \\
CaP-X~\cite{fu2026cap} & N/A & \checkmark & 14.0 & 12.0 & 18.0 & 22.0 & 17.0 & 26.0 & -- & -- & 16.3$^\dagger$ & 20.0$^\dagger$ & 18.2$^\dagger$ \\
\altrow
RAT~\cite{zhang2026playful} & N/A & \checkmark & 31.0 & 29.0 & 63.0 & 61.0 & 36.0 & 43.0 & -- & -- & 43.3$^\dagger$ & 44.3$^\dagger$ & 43.8$^\dagger$ \\
Harness VLA~\cite{zhang2026harness} & N/A & \checkmark & 94.0 & 80.0 & 88.0 & 90.0 & 87.0 & 87.0 & 71.0 & 62.0 & 85.0 & 79.8 & 82.4 \\
\midrule
\multicolumn{14}{l}{\textit{Trained open-source models}} \\
AgenticRoboRL~\cite{liu2026agenticroborl} & 9B & \checkmark & 96.0 & 86.0 & 96.0 & 95.0 & 54.0 & 61.0 & 41.0 & 39.0 & 71.8 & 70.3 & 71.0 \\
\altrow
SenseNova-RoboRSI~\cite{cai2026has} & 27B & \checkmark & 87.0 & 78.0 & 99.0 & 99.0 & 70.0 & 76.0 & 55.0 & 50.0 & 77.8 & 75.8 & 76.8 \\
Guava~\cite{liu2026guava} & 4B & $\times$ & 26.0 & 25.0 & 60.0 & 60.0 & 38.0 & 39.0 & 14.0 & 3.0 & 34.5 & 31.8 & 33.1 \\
\altrow
Neso~\cite{li2026neso} & 27B & $\times$ & 61.0 & \underline{72.0} & 25.0 & 18.0 & 17.0 & 25.0 & 7.0 & 2.0 & 27.5 & 29.3 & 28.4 \\
PEAR~\cite{tang2026training} & 27B & $\times$ & 74.0 & 65.0 & 82.0 & 89.0 & 38.0 & 36.0 & \underline{51.0} & \underline{36.0} & 57.4 & 57.5 & 57.5 \\
\altrow
RoMA~\cite{hu2026roma} & 27B & $\times$ & 73.8 & 67.8 & 53.2 & 53.6 & 38.2 & 49.8 & 25.0 & 24.0 & 47.6 & 48.8 & 48.2 \\
SenseNova-RoboRSI~\cite{cai2026has} & 27B & $\times$ & \underline{79.0} & 66.0 & \underline{93.0} & \underline{96.0} & \underline{50.0} & \underline{52.0} & 32.0 & 24.0 & \underline{63.5} & \underline{59.5} & \underline{61.5} \\
\altrow
\ac{method} (Ours) & 27B & $\times$ & \textbf{82.0} & \textbf{83.0} & \textbf{94.0} & \textbf{99.0} & \textbf{79.0} & \textbf{89.0} & \textbf{60.0} & \textbf{61.0} & \textbf{78.8} & \textbf{83.0} & \textbf{80.9} \\
\bottomrule
\end{tabular}
\caption{\textbf{Comparisons on LIBERO-PRO}. Exp. indicates whether a method uses experience from the evaluation tasks. Bold and underline mark the best and the second best among the methods without experience. $^\dagger$\,Average over the three reported suites.}\vspace{-10pt}
\label{tab:liberopro_reported}
\end{table*}

\begin{table}[t]
\centering
\renewcommand{\arraystretch}{0.9}
\setlength{\tabcolsep}{11.43pt}
\begin{tabular}{clcc}
\toprule
\# & Method & Model size & Success (\%) \\
\midrule
1 & AgenticRoboRL~\cite{liu2026agenticroborl} & 9B & 16.9 \\
\altrow
2 & PEAR~\cite{tang2026training} & 27B & 38.7 \\
3 & SenseNova-RoboRSI~\cite{cai2026has} & 27B & 47.7 \\
\altrow
4 & \ac{method} (Ours) & 27B & \textbf{53.8} \\
\bottomrule
\end{tabular}
\caption{\textbf{Generalization on ManiSkill3}. \ac{method} achieves the best performance on unseen tasks under a different simulator.}
\label{tab:maniskill}
\end{table}

\begin{table}[t]
\centering
\renewcommand{\arraystretch}{0.9}
\setlength{\tabcolsep}{3.67pt}
\begin{tabular}{clcccccc}
\toprule
\# & Training & Comp.\ tools & Fail.\ turns & Refl. & Task & Pos. & Overall \\
\midrule
1 & SFT & -- & -- & -- & 71.2 & 76.7 & 74.0 \\
\altrow
2 & SFT & \checkmark & -- & -- & 74.3 & 80.0 & 77.1 \\
3 & Failure Replay & \checkmark & \checkmark & -- & 77.0 & 79.5 & 78.3 \\
\altrow
4 & \acs{reft} (Ours) & \checkmark & \checkmark & \checkmark & 78.8 & 83.0 & 80.9 \\
\bottomrule
\end{tabular}
\caption{\textbf{Ablation study on LIBERO-PRO}. Success rates (\%) with the complementary toolset (Comp.\ tools), failure turns (Fail.\ turns), and reflection (Refl.). Each proposed component improves the overall success rate.}
\label{tab:ablation}
\end{table}

\begin{table}[t]
\centering
\renewcommand{\arraystretch}{0.9}
\setlength{\tabcolsep}{12.78pt}
\begin{tabular}{clccc}
\toprule
\# & Method & Task & Pos. & Overall \\
\midrule
1 & SFT w/ Comp.\ tools & 74.3 & 80.0 & 77.1 \\
\altrow
2 & GRPO~\cite{shao2024deepseekmath} & 74.5 & 81.8 & 78.1 \\
3 & RFT~\cite{yuan2023scaling} & 75.5 & 79.8 & 77.6 \\
\altrow
4 & \acs{reft} (Ours) & \textbf{78.8} & \textbf{83.0} & \textbf{80.9} \\
\bottomrule
\end{tabular}
\caption{\textbf{Comparison with \acs{rl} and self-training methods on LIBERO-PRO}. Success rates (\%) of methods built on the same \acs{sft} model. \acs{reft} brings the largest improvement.}
\label{tab:rl}
\end{table}

\noindent\textbf{Failure audit and reflection generation}. The failure turn $k$ and the reflection $R$ are essential for guiding the agent to correct its mistakes, yet obtaining them poses two challenges. First, simulator states alone can hardly reveal the root cause of a failure. A wrong manipulation may stem from an earlier perception error, which leaves no trace in the simulator states. Second, the reflection guides a new rollout that resumes from an intermediate turn, so it must not reveal the specifics of the future states and actions, such as what happens after turn $k$, concrete coordinates, or exact tool calls. We therefore specialize the audit agent in two aspects.

\noindent (1) \textit{Multi-source inputs}. As shown in Figure~\ref{fig:reft}~(b), we feed the audit agent three types of evidence that cross-validate each other: (i) Simulator states after each physical action, including object positions, object poses, and the truth values of task predicates. As privileged information, they are accurate and unaffected by occlusion or image distortion, which makes errors in object positions and task progress easy to locate. (ii) Frames sampled in temporal order, each tagged with a text label of its turn. Since the agent only observes what it actively queries, these frames supply the evidence that it missed during execution. (iii) The compressed text trajectory of the agent, which gives a direct hint. Cross-checked against the other two, it shows exactly which turn's action caused the failure.

\noindent (2) \textit{Post-audit check}. We further filter out reflections that may leak information. Specifically, we search each reflection for numbers and for keywords that refer to future events or privileged information, and remove the matched samples from training. This brings two benefits. First, no detail of the failed episode is leaked, so the agent can still infer its actions causally from the current observations. Second, the reflections give only high-level guidance without concrete tool calls. The agent thus decides its own actions, which preserves the near-on-policy benefit of self-training.

\noindent\textbf{\ac{reft} details}. We first roll out the agent once for each task and seed, audit all failed episodes with the specialized audit agent, and save the simulator states for replay. For each failed episode, we replay the task three times from turn $k$ given $R$ following Eq.~\eqref{eq:reft}, and keep the successful rollouts. We find two training schemes feasible. One continues training from the previous weights~\cite{gulcehre2023reinforced}. The other~\cite{singh2023beyond} retrains the base model on the mixture of the previous training data and the recovered rollouts. We adopt the latter and use GPT-6.2-Astra as the default \ac{llm} of the audit agent. In addition to using a proprietary model as the audit agent, we also find it feasible to train a standalone audit agent (Table~\ref{tab:audit}).

\section{Experiments}
\label{sec:experiments}

\newcounter{iterfig}\setcounter{iterfig}{\value{figure}}\stepcounter{figure}

\subsection{Experimental Setup}
\label{sec:exp-setup}
\noindent\textbf{Training set}. In this paper, all training assets are from LIBERO~\cite{liu2023libero}. The tasks contain the original 130 LIBERO tasks and new tasks generated by an \ac{llm} that randomly composes LIBERO assets, following~\cite{zhang2026playful}. The resulting training repository contains 610 tasks in total. We then use GPT-6.1-Sol as the teacher to collect demonstrations using different seeds, yielding $\sim$2,800 trajectories. For \ac{reft}, we roll out the \ac{sft} agent once for each training task and seed, and replay each failed episode three times from its failure turn. This yields $\sim$2,300 successful rollouts after the post-audit check.

\noindent\textbf{Evaluation set}. For in-domain evaluation, we use the Position and Task settings of LIBERO-PRO~\cite{zhou2025libero} with the in-domain assets but different tasks or layouts, following~\cite{fu2026cap}. In addition to the commonly used \textit{Spatial}, \textit{Object}, and \textit{Goal} suites, we also include the \textit{Long} task suite where the long-trajectory tasks are more challenging.
To evaluate generalization, we further evaluate on 13 ManiSkill3~\cite{tao2024maniskill3} tasks with the same Franka Panda embodiment but different tasks and scenes. Each task has 3 variants, yielding 39 evaluation tasks. For both benchmarks, each evaluation task is run with 10 seeds. On LIBERO-PRO, the overall success rate is the mean over the Task and Position settings.

\noindent\textbf{Competing methods}. We compare \ac{method} with two groups of methods. The first group builds harnesses for proprietary models, including CaP-X~\cite{fu2026cap}, RAT~\cite{zhang2026playful}, and Harness VLA~\cite{zhang2026harness}. The second group trains open-source models, including Guava~\cite{liu2026guava}, Neso~\cite{li2026neso}, PEAR~\cite{tang2026training}, RoMA~\cite{hu2026roma}, SenseNova-RoboRSI~\cite{cai2026has}, and AgenticRoboRL~\cite{liu2026agenticroborl}. We report results from the original papers, and for the tasks that were absent from the original papers, we run them in their own environment and code setup to ensure a fair comparison. Since \ac{method} uses no hindsight or experience during evaluation, we mainly compare it with methods without experience.

\begin{figure}[!t]
\centering
\includegraphics[width=\columnwidth]{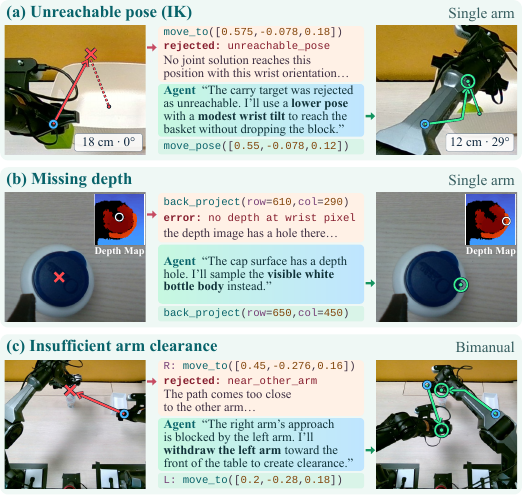}
\caption{\textbf{Handling real-world tool-use errors}. \acs{method} encounters real-world tool-use errors unseen in simulation training, yet it can reasonably react to them by (a) switching to an alternative tool, (b) querying a different depth position, and (c) retracting an arm for bimanual manipulation. \textcolor{fbred}{Red} crosses mark the failed requests caused by real-world deployment or a different embodiment. \textcolor{fbblue}{Blue} and \textcolor{fbgreen}{green} circles mark motion starts and goals. In (c), R and L denote tool calls for the right and left arms. Black pixels in the depth maps of (b) indicate missing values.}
\label{fig:real-feedback}
\end{figure}

\noindent\textbf{Implementation details}. We fine-tune Qwen3.8-27B~\cite{qwen38} on A800 GPUs with a batch size of 16 and an initial learning rate of $10^{-5}$, which follows a cosine decay to 0.3 of its initial value. We train for 3 epochs in \ac{sft} and 2 epochs in \ac{reft}. 

\subsection{Comparisons on LIBERO-PRO}
\label{sec:exp-liberopro}
Following~\cite{fu2026cap}, we evaluate on the in-domain LIBERO-PRO benchmark, where the Position and Task settings swap object positions and change the task, respectively. Some methods use experience obtained on the evaluation tasks, such as task-specific notes, recipes, or memory~\cite{cai2026has,liu2026agenticroborl,zhang2026harness}, which provides hindsight information. We thus focus on the fair setting without experience. In this setting, \ac{method} notably outperforms the trained models without experience (Table~\ref{tab:liberopro_reported}), with an overall success rate of 80.9\%. It even performs better than the trained models guided by hindsight experience.

\subsection{Generalization on ManiSkill3}
\label{sec:exp-maniskill}
We further evaluate on ManiSkill3~\cite{tao2024maniskill3}, which is built on the SAPIEN physics simulator~\cite{xiang2020sapien} and whose task setups differ from our training domain. For each method, we adapt the low-level simulator control to ManiSkill3 while keeping its own harness, so that every method runs with the harness it is trained with and can show its own strength. No method is fine-tuned on ManiSkill3 or uses ManiSkill3-specific experience. Although no \ac{vla} is available in this environment, \ac{method} still performs better than prior methods (Table~\ref{tab:maniskill}), suggesting that it adapts to different sets of tools.

\subsection{Ablation Study}
\label{sec:exp-ablation}
\noindent\textbf{Effectiveness of each component}. We add the components step by step in Table~\ref{tab:ablation}. The single toolset (row~1) provides only direct query for perception. For execution, it keeps both the \ac{vla} and scripts, since the former suits fine control and the latter generalizes better. Compared with it, the complementary toolset improves the \ac{sft} model (row~2). Replaying from failure turns improves Task success (row~3), as the agent learns to avoid errors at the failure turns. Adding reflection further improves both settings (row~4).

\noindent\textbf{Comparison with \ac{rl} and self-training methods}. All methods in Table~\ref{tab:rl} build on the same \ac{sft} model with the complementary toolset (row~1). GRPO~\cite{shao2024deepseekmath} (row~2) and RFT~\cite{yuan2023scaling} (row~3) sample unguided rollouts from the initial state. RFT uses as many self-generated rollouts as \ac{reft}. Table~\ref{tab:rl} shows that \ac{reft} (row~4) yields larger gains than the other methods, suggesting that reflection-guided resampling from failures is more effective than unguided exploration. Additionally, Figure~\ref{fig:iter} shows that \ac{reft} yields larger improvements than GRPO across training iterations.

\noindent\textbf{Choice of the audit agent}. \ac{reft} uses GPT-6.2-Astra as the audit agent by default, which incurs additional costs. We thus train a standalone audit agent by fine-tuning Qwen3.8-27B on about 2,200 audits produced by GPT-6.2-Astra for failed teacher rollouts, and run \ac{reft} with the trained audit agent. As shown in Table~\ref{tab:audit}, the trained audit agent achieves a comparable overall success rate (80.8\% vs.\ 80.9\%). This suggests that \ac{reft} can run with an open-source audit agent.

\begin{figure}[t]
\centering
\begin{minipage}[t]{0.52\columnwidth}
\vspace{0pt}
\centering
\footnotesize
\renewcommand{\arraystretch}{1.3    }
\setlength{\tabcolsep}{4pt}
\begin{tabular}{clc}
\toprule
\# & Audit agent & Overall \\
\midrule
1 & GPT-6.2-Astra & 80.9 \\
\altrow
2 & Trained Qwen3.8-27B & 80.8 \\
\bottomrule
\end{tabular}
\captionof{table}{\textbf{Choice of the audit agent}. Overall success rates (\%) on LIBERO-PRO. In addition to the off-the-shelf GPT-6.2-Astra, a trained audit agent yields comparable performance.}
\label{tab:audit}
\end{minipage}\hfill
\begin{minipage}[t]{0.44\columnwidth}
\vspace{0pt}
\centering
\includegraphics[width=\linewidth]{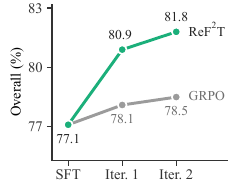}
\edef\savedfigure{\the\value{figure}}\setcounter{figure}{\value{iterfig}}%
\captionof{figure}{\textbf{Effect of \acs{reft} iterations} on LIBERO-PRO.}
\label{fig:iter}
\setcounter{figure}{\savedfigure}
\end{minipage}
\end{figure}

\noindent\textbf{Effect of \ac{reft} iterations}. \ac{reft} can be applied for multiple iterations. In each iteration, we roll out the latest model, audit and replay its failed episodes, and retrain the model with the newly recovered rollouts added to the training data. Figure~\ref{fig:iter} shows improvements over iterations, where Iter.~1 and Iter.~2 for GRPO denote checkpoints with roughly as many rollouts as \ac{reft}. The first iteration of \ac{reft} improves the overall success rate from 77.1\% to 80.9\%, and the second iteration further improves it to 81.8\%. This shows that \ac{reft} can further improve the agent. Since the second gain is relatively limited, we use the first iteration in the other experiments.

\noindent\textbf{Inference efficiency}. We compare the response latency of the 27B models in Table~\ref{tab:latency}. Each model is served on a single A800 GPU and handles one request at a time, with its own inference engine and reasoning budget. Following~\cite{guo2026fast}, the latency is the time from submitting an observation to receiving the complete tool call, measured on LIBERO-PRO episodes sampled evenly from the Task and Position settings of the four suites. \ac{method} (row~3) takes 3.1 seconds per response on average, which is over 50$\times$ faster than PEAR~\cite{tang2026training} (row~1) and 5.8$\times$ faster than SenseNova-RoboRSI~\cite{cai2026has} (row~2), while achieving the highest overall success rate. PEAR is slower due to its long reasoning. The efficiency of \ac{method} comes from its lightweight rationales and tool calls, with a median of 65 output tokens per response.

\begin{figure*}[!t]
\centering
\vspace{-5pt}
\includegraphics[width=\textwidth]{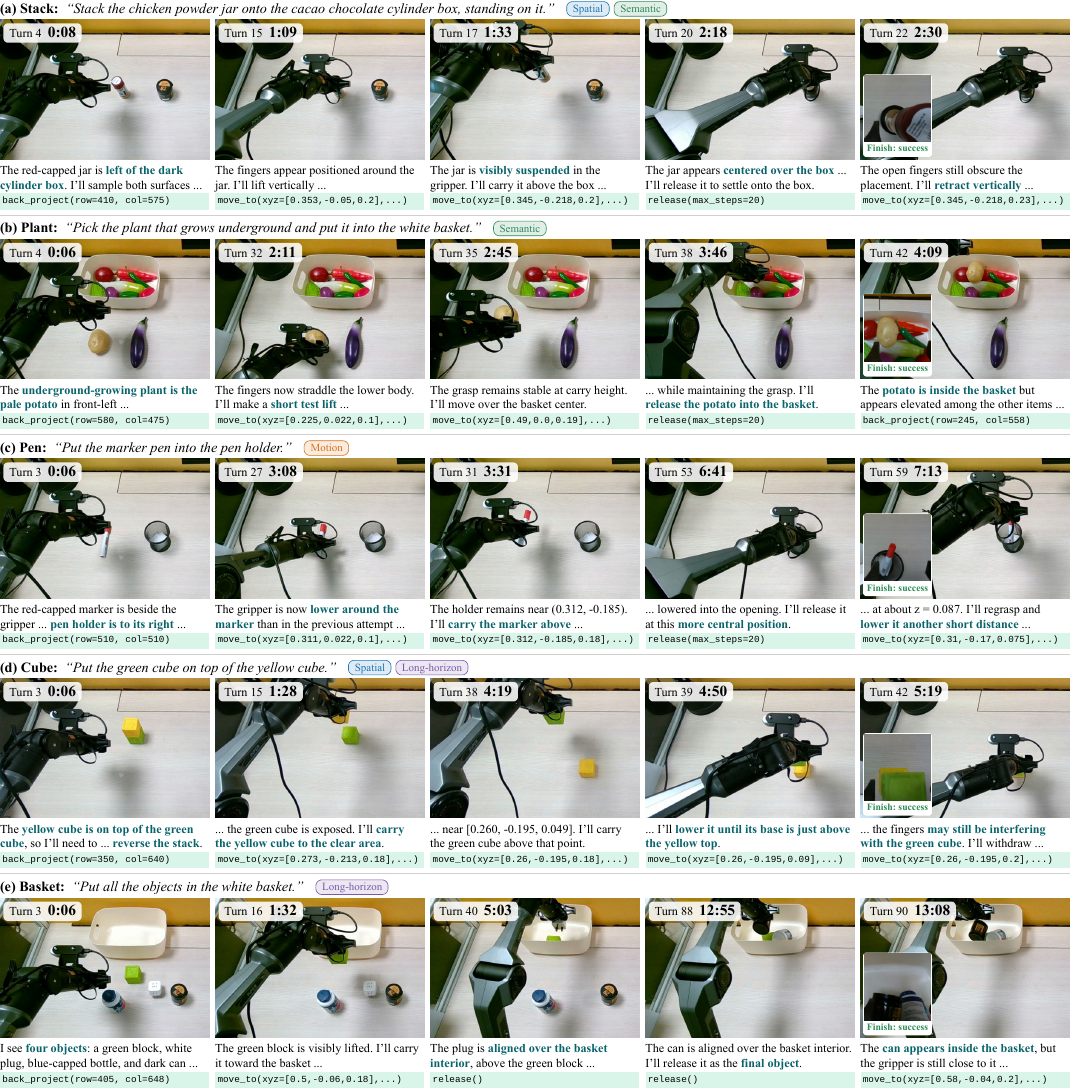}
\caption{\textbf{Real-world execution of \acs{method} on five single-arm tasks}. Each row shows a successful trial from the front camera, with the task instruction and the abilities it requires above it (\textcolor{tagspatial}{Spatial}, \textcolor{tagsemantic}{Semantic}, \textcolor{tagmotion}{Motion}, and \textcolor{taglong}{Long-horizon}). Below each frame is the text output of the agent at that turn, with the key observations and decisions highlighted, and the tool call it issues. Although trained only in simulation with the Franka arm, \acs{method} generalizes to these real-world tasks on a different robot arm.}
\label{fig:real}
\end{figure*}

\begin{figure*}[!t]
\centering
\includegraphics[width=\textwidth]{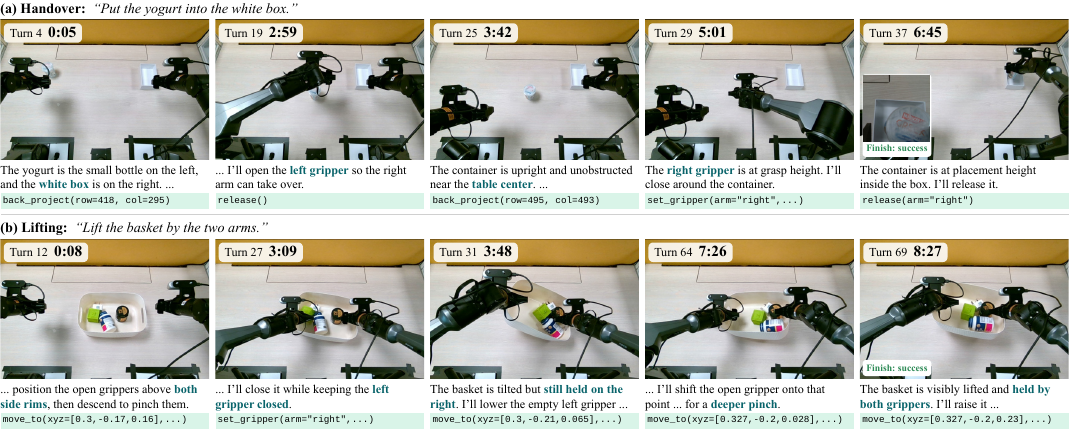}
\caption{\textbf{Real-world execution of \acs{method} on two bimanual tasks}. Each row shows five turns from a successful trial. Each frame gives the turn index and elapsed time, with the agent's rationale and tool call below. Colored text highlights key observations and decisions. Although trained only with a single arm in simulation, \acs{method} adapts to these real-world bimanual tasks.}
\label{fig:bimanual}
\end{figure*}

\begin{table}[t]
\centering
\renewcommand{\arraystretch}{0.9}
\setlength{\tabcolsep}{4.48pt}
\begin{tabular}{clccc}
\toprule
\# & Method & Output tokens & Latency (s) & Success (\%) \\
\midrule
1 & PEAR~\cite{tang2026training} & 644 & 163.5 & 57.5 \\
\altrow
2 & SenseNova-RoboRSI~\cite{cai2026has} & 372 & 18.1 & 61.5 \\
3 & \ac{method} (Ours) & \textbf{65} & \textbf{3.1} & \textbf{80.9} \\
\bottomrule
\end{tabular}
\caption{\textbf{Inference efficiency of 27B models on LIBERO-PRO}. We report median output tokens and mean latency per response on one A800 GPU with one request at a time, and overall success rate.}
\label{tab:latency}
\end{table}

\subsection{Real Robot Experiments}
\label{sec:real}
Although \ac{method} is trained only in simulation (LIBERO) with the Franka Panda arm, we study its generalization to the real world on a different embodiment, the AgileX Piper, with a single arm and with two arms. The embodiment and bimanual setting are not seen in training. We deploy \ac{method} on a dual-arm AgileX Piper platform, with a front RealSense D455 and wrist-mounted D435i RGB-D cameras. Without a \ac{vla}, the agent uses scripted motion primitives and perception tools.

\noindent\textbf{\ac{method} can recover from unseen real-world tool-use errors}. Due to the gap between simulation and the real world, the agent encounters problems that never appear in simulation, such as incomplete depth maps, motions that the new embodiment cannot reach, and conflicts between two arms. A capable agent should adapt to such changes in environment and embodiment by itself. Figure~\ref{fig:real-feedback} shows how \ac{method} uses tool feedback to decide what to change before retrying. In (a), the inverse kinematics (IK) solver of Piper rejects a position-only motion as unreachable. The agent instead switches to an alternative tool in the complementary toolset that changes position and orientation jointly, and reaches the basket with a lower, tilted pose. In (b), the wrist camera provides no depth at the bottle cap, and the agent instead queries the visible bottle body. In (c), the right arm's path passes too close to the left arm, and the agent instead retracts the left arm before retrying the motion. Though these errors are \textit{unseen} during training in simulation, \ac{method} handles them flexibly.

\begin{table}[!t]
\centering
\renewcommand{\arraystretch}{0.9}
\setlength{\tabcolsep}{1.79pt}
\begin{tabular}{clcccccc}
\toprule
\# & Method & (a) Stack & (b) Plant & (c) Pen & (d) Cube & (e) Basket & SR \\
\midrule
1 & Qwen3.8-27B~\cite{qwen38} & 0/5 & 0/5 & 0/5 & 0/5 & 0/5 & 0.0 \\
\altrow
2 & PEAR~\cite{tang2026training} & 0/5 & \textbf{4/5} & 0/5 & 0/5 & 2/5 & 24.0 \\
3 & \ac{method} (Ours) & \textbf{5/5} & \textbf{4/5} & \textbf{3/5} & \textbf{2/5} & \textbf{3/5} & \textbf{68.0} \\
\bottomrule
\end{tabular}
\caption{\textbf{Real robot experiments on a single AgileX Piper arm}. Trained on simulated data with the Franka robot arm, \ac{method} generalizes to real-world deployment with novel tasks and objects on a different robotic arm. SR denotes the success rate (\%).}
\label{tab:real}
\end{table}

\noindent\textbf{Single-arm evaluation}. On a single Piper arm, a real-world embodiment unseen in training, we evaluate on five tasks and compare \ac{method} with its base model Qwen3.8-27B~\cite{qwen38} and PEAR~\cite{tang2026training}. PEAR runs with its original agent loop, prompts, and action interface, which we adapt to the Piper platform, and the base model shares the harness of \ac{method}.

\noindent (1) \textit{Task setup}. The five tasks are shown in Figure~\ref{fig:real}: (a) stacking a chicken powder jar onto a cacao box, (b) putting the plant that grows underground into a basket, (c) inserting a marker pen into a pen holder, (d) putting a green cube onto a yellow cube that initially lies on top of it, and (e) putting four objects into a basket. They cover spatial reasoning, semantic understanding, complex motions such as wrist rotation, multi-step planning, and long-horizon execution. Each method runs 5 trials per task, giving 25 trials in total. A trial is judged by a human operator and counted as successful only if the task is completed within the time limit, including both reasoning and execution. The time limit is 30 minutes for task (e) and 10 minutes for the others.

\noindent (2) \textit{Quantitative analysis}. As shown in Table~\ref{tab:real}, the base model (row~1) fails in all trials. PEAR (row~2) succeeds in 6 of 25 trials. It mainly succeeds on simple pick-and-place, with 4 of 5 trials on Plant and 2 of 5 on the long-horizon Basket task. However, it fails in all trials of Stack, Pen, and Cube, which require more precise grasping and placement. In contrast, \ac{method} (row~3) succeeds on every task with 17 of 25 trials in total, notably better than both compared methods.

\noindent (3) \textit{Qualitative analysis}. As visualized in Figure~\ref{fig:real}, \ac{method} shows reasoning, localization, and long-horizon abilities in the real world. For semantic reasoning, it identifies the potato as the plant that grows underground (b). It also infers that the instruction implicitly requires reversing the stack, since the yellow cube initially lies on the green cube (d). For precise placement, it localizes small objects and small placement surfaces, such as the cube (d), the pen holder (c), and the jar (a). For long-horizon execution, it tracks the four objects one by one until the final one is placed (e).

\begin{table}[!t]
\centering
\renewcommand{\arraystretch}{0.9}
\setlength{\tabcolsep}{4.07pt}
\begin{tabular}{cllcc}
\toprule
\# & Task & Instruction & Trials & Success (\%) \\
\midrule
(a) & Handover & Put the yogurt into the white box. & 10 & 70.0 \\
\altrow
(b) & Lifting & Lift the basket by the two arms. & 10 & 70.0 \\
\bottomrule
\end{tabular}
\caption{\textbf{Bimanual experiments on the dual-arm AgileX Piper platform}. Trained only with a single arm in simulation, \acs{method} controls both arms to complete cooperative tasks.}
\label{tab:bimanual}
\end{table}

\noindent\textbf{Bimanual potential}. We further explore whether \ac{method} generalizes not only to the real world but also to a bimanual embodiment that additionally requires cross-arm coordination. A single \ac{method} model controls both arms without task-specific guidance on coordination. Specifically, we design two tasks: (a) handover, where the yogurt on the left is put into the box on the right and neither arm can reach both, and (b) lifting, where the two arms lift a basket together. We run 10 trials for each task. As shown in Table~\ref{tab:bimanual}, \ac{method} achieves a success rate of 70.0\% on both tasks. In the handover task, the agent plans the handover properly and coordinates the positions of the two arms (Figure~\ref{fig:teaser}~(b) and Figure~\ref{fig:bimanual}~(a)). In the lifting task, the two arms cooperate to lift the basket without dropping the objects inside (Figure~\ref{fig:bimanual}~(b)).

\section{Conclusion}
\label{sec:conclusion}
We presented \ac{method} and showed that an open-source robot-use agent can be trained from a \ac{vlm} with an effective self-training scheme paired with a proper harness. The harness provides a complementary toolset whose tools serve related or partially overlapping functions from different perspectives. They offer alternative solutions under tool failures, while the tool-calling protocol remains simple to learn. On top of the agent fine-tuned on teacher demonstrations, \ac{reft} resumes failed rollouts from the failure turns under the guidance of reflections from an audit agent. It directly corrects the agent's wrong behaviors at the failure turns and is more effective than unguided self-exploration. Trained only in simulation with LIBERO assets and a single Franka arm, \ac{method} outperforms prior trained methods on LIBERO-PRO and ManiSkill3 with faster inference. It also generalizes to real-world tasks on unseen AgileX Piper single-arm and bimanual setups, and handles tool-use errors that are unseen in training.

\textit{Limitations}. First, although training on simulated LIBERO-based data already shows considerable generalization, the diversity of the training data and actions is relatively limited. We plan to scale up the simulated data and expect the generalization ability to improve further. Second, \ac{method} uses lightweight outputs and tool calls, which facilitates effective learning from a relatively small amount of collected data. In future work, we hope to unlock richer tool calls and code generation with more data, making the agent more flexible. Third, \ac{reft} restores simulator snapshots and uses privileged simulator states for failure audits, so it currently fits simulation better and is hard to run directly on real robots. Nevertheless, the agent trained purely in simulation already generalizes to real robots, which mitigates this limitation. Finally, there is still room for the agent to evolve over more iterations, which we will address in future work.


\bibliographystyle{plainnat}
\bibliography{references}

\end{document}